\documentclass[11pt]{article}

\usepackage[preprint]{acl}

\usepackage{times}
\usepackage{latexsym}
\usepackage{subcaption}
\usepackage[T1]{fontenc}

\usepackage[utf8]{inputenc}

\usepackage{microtype}

\usepackage{inconsolata}

\usepackage{graphicx}
\usepackage{booktabs}
\usepackage{tabularx}
\usepackage{threeparttable}
\usepackage{bbm}
\usepackage{amsmath}
\usepackage{amssymb}

\title{PhiLiveBench: Benchmarking LLMs in Agentic Frameworks for Earth Observation}

\author{
  \textbf{Riccardo D'Ercole\textsuperscript{1,*}},
  \textbf{Kaushik Pillalamarri\textsuperscript{1,2,*}},
  \textbf{Eva Gmelich Meijling\textsuperscript{1,*}},
  \\
  \textbf{Chiara Maria Cocchiara\textsuperscript{1}}
  \textbf{Ranga Raju Vatsavai\textsuperscript{2}},
  \textbf{Nicolas Longépé\textsuperscript{1}}
  \\
  \\
  \textsuperscript{1}European Space Agency $\Phi$-lab, ESRIN, Frascati, Italy
  \\
  \textsuperscript{2}North Carolina State University, Raleigh, NC, USA
  \\
  \small{\textsuperscript{*}Equal contribution.}
}

\begin{document}
\maketitle
\begin{abstract}
    Earth Observation (EO) workflows require agents to retrieve heterogeneous data, coordinate specialised tools, execute multi-step analyses, and interpret scientific outputs. Yet existing benchmarks often rely on static environments or evaluate execution trajectories and final answers separately, limiting their ability to assess the reliability of agents operating on real-world EO resources. We introduce \textbf{PhiLiveBench}, a benchmark of 261 human-validated tasks supported by a Model Context Protocol (MCP) ecosystem enabling single- and multi-agent execution across live, snapshot-dependent, and fixed information sources. PhiLiveBench assigns outcome evaluations by answer type, combining deterministic and numerical verification, rubric-based assessment of open-ended answers, and agent-as-a-judge inspection of generated artifacts, while tool and agent execution trajectories are scored separately. Across 12 model configurations, the best-performing model, DeepSeek-V4-Flash-Vision-Exp, achieves an overall score of only 0.856 on a 0--2 scale. Results reveal persistent difficulties in cross-agent synthesis and producing verifiable scientific outputs. Moreover, EO-specialised LLMs do not consistently improve performance, the benefits of multi-agent delegation depend on the underlying model, and following the expected sequence of tool calls does not necessarily lead to better answers. These findings highlight the need to assess both procedural competence and scientific validity when benchmarking agentic EO systems.

\end{abstract}
\section{Introduction}

\begin{figure*}[!h]
    \centering

    \begin{subfigure}{\textwidth}
      \centering
      \includegraphics[width=\textwidth]{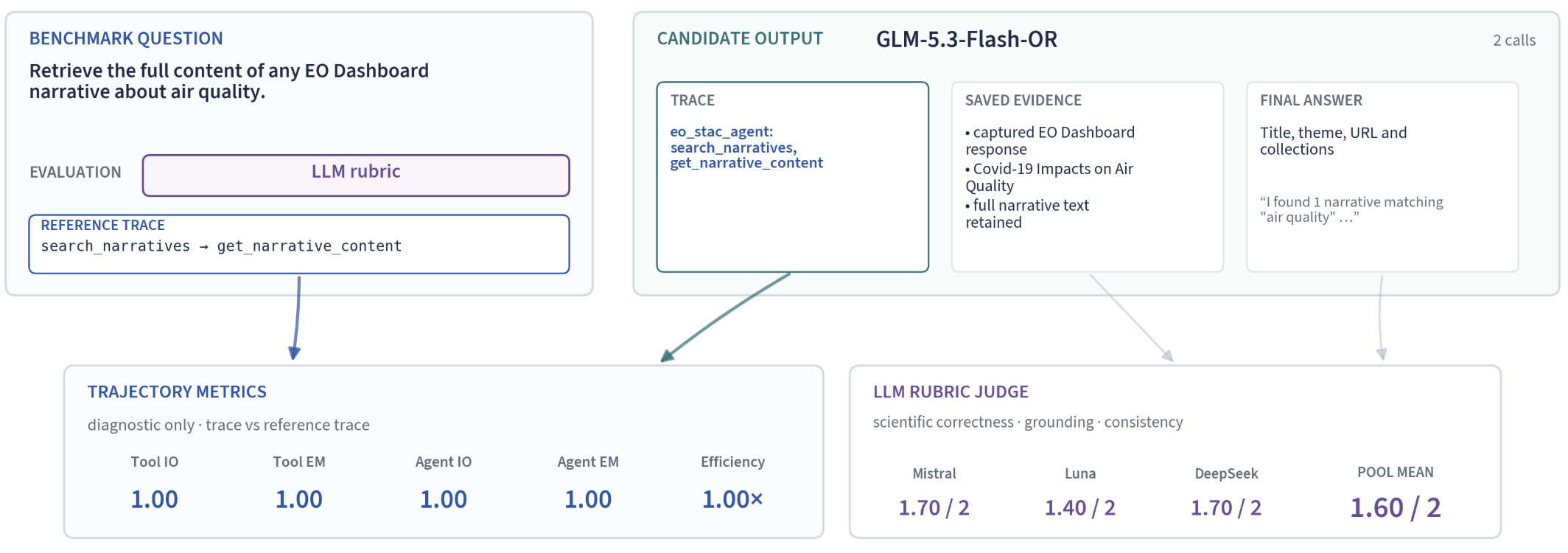}
      \caption{LLM-as-a-judge evaluation of a retrieved air-quality narrative.}
      \label{fig:eval-example-laj}
    \end{subfigure}

    \vspace{0.8em}

    \begin{subfigure}{\textwidth}
      \centering
      \includegraphics[width=\textwidth]{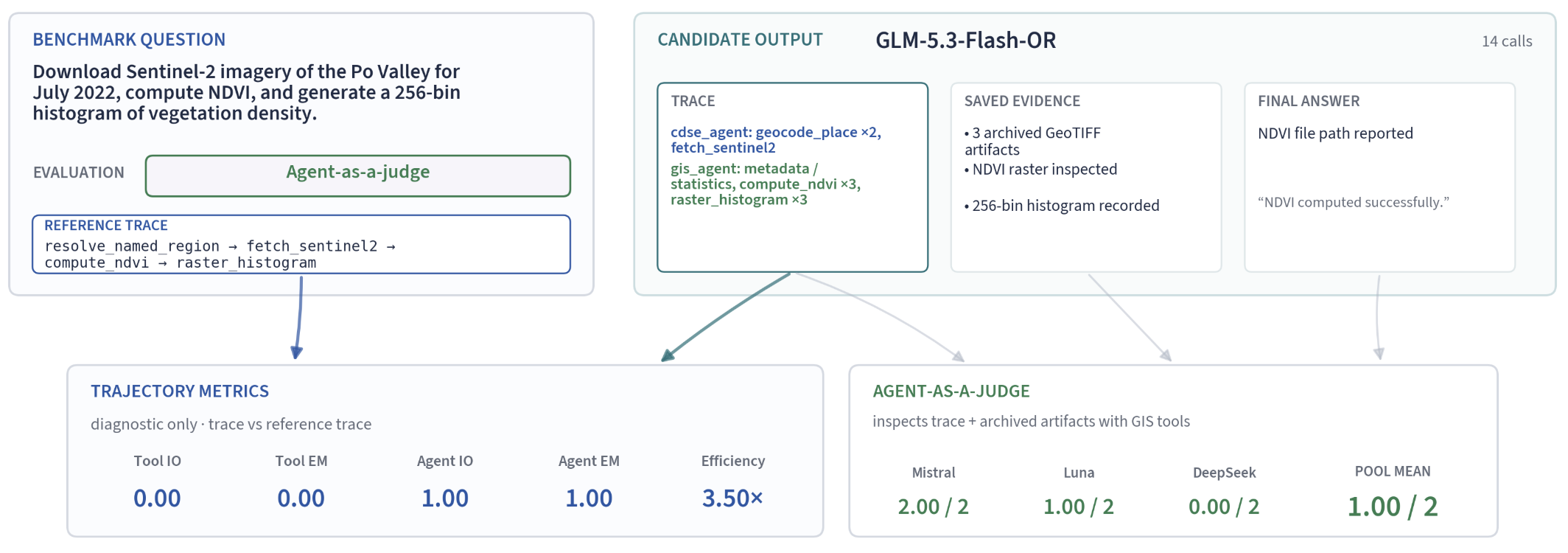}
      \caption{Agent-as-a-judge evaluation of a Po Valley NDVI histogram task.}
      \label{fig:eval-example-aaj}
    \end{subfigure}

    \caption{Examples of the two model-based evaluation routes in PhiLiveBench.
    In both cases, deterministic trajectory metrics compare the candidate trace
    with the reference trace, reporting tool and agent matching in exact match
    (EM) and in order (IO), together with call efficiency. These metrics are
    diagnostic and are not blended with the judge score.
    \textbf{(a)}~For LLM-as-a-judge (LAJ), each judge assesses the saved evidence
    and final answer for scientific correctness, grounding, completeness, and
    internal consistency.
    \textbf{(b)}~For agent-as-a-judge (AAJ), each judge can additionally inspect
    the execution trace and invoke specialist tools to examine the archived
    artifacts. Individual scores from Mistral, Luna, and DeepSeek are shown
    alongside their pool mean.}
    \label{fig:evaluation-routes}
  \end{figure*}

Recent advances in large language models (LLMs) have expanded their role from question-answering systems toward agents capable of planning, tool use, and iterative reasoning \cite{yao2022react,schick2023toolformer, wu2023autogen}. This transition is particularly relevant to Earth Observation (EO), where scientific analysis relies on heterogeneous and distributed resources, including satellite and climate archives, geographic information systems (GIS), scientific literature, knowledge graphs, and computational models. Rather than requiring LLMs to internalize extensive domain-specific knowledge, tool-augmented approaches enable agents to access external information and computational capabilities, coordinate multi-step analytical workflows, and synthesize evidence from multiple sources \cite{lewis2020retrieval, schick2023toolformer,yao2022react}. Recent developments in geospatial AI reflect this direction, with systems such as GeoGPT \cite{zhang2023geogptunderstandingprocessinggeospatial}, GeoAgent \cite{huang2024geoagent}, UnivEARTH \cite{kao2026towards}, OpenEarthAgent \cite{shabbir2026openearthagent} and Zephyrus \cite{varambally2026zephyrus} exploring the integration of LLMs with geospatial tools, data services, and executable analytical workflows. These developments shift the central challenge from domain knowledge retrieval alone toward the reliable orchestration of tools, execution of scientifically appropriate procedures, and grounding of generated conclusions in observable evidence.

Evaluating such agents requires more than final-answer accuracy, as failures may arise from incorrect tool selection, invalid arguments, inappropriate workflow sequencing, or misinterpretation of intermediate results, while different trajectories may lead to equally valid conclusions. General-purpose benchmarks have increasingly addressed these challenges: GAIA \cite{mialon2024gaia} evaluates multi-step reasoning and tool use, AgentBench \cite{liu2024agentbench} examines multi-turn interactions with external environments, and $\tau$-bench \cite{yao2024tau} assesses task completion through resulting environment states and consistency across repeated executions. These developments highlight the importance of evaluating both agent behavior and observable outcomes.

The complexity of live agentic environments raises questions about the trade-offs between model scale, computational efficiency, and domain-specific capabilities.
As agents increasingly delegate computation to external tools, smaller domain-specialized models may offer a computationally efficient alternative to larger general-purpose models. Some earlier works have shown fine-tuning has improved tool use and multi-step reasoning in geospatial settings \cite{kao2026towards,shabbir2026openearthagent}, whereas others show EO-specific instruction tuning improves tool orchestration without consistently improving end-to-end task performance \cite{pillalamarri2026evaluating}. Whether better tool orchestration translates into scientifically valid outcomes therefore remains open, motivating a comparison of general-purpose and domain-specialized models under common operational conditions.

We introduce \emph{PhiLiveBench}, a benchmark and extensible Model Context Protocol (MCP) ecosystem for evaluating single- and multi-agent systems across heterogeneous EO sources and live scientific workflows. Evaluation combines deterministic verification of tool interactions and quantitative outputs with evidence-grounded, rubric-based assessment of open-ended responses, while preserving execution trajectories and artifacts for reproducibility. We investigate two research questions: \emph{(i)} How reliably can LLM agents execute multi-step scientific workflows across heterogeneous and evolving EO environments? \emph{(ii)} Does EO specialisation improve tool orchestration, evidence grounding, and scientific interpretation compared with general-purpose models?

Furthermore, our contributions are:
\begin{enumerate}
\item \textbf{An open and extensible agentic EO ecosystem:} a suite of MCP servers and an orchestration framework supporting single- and multi-agent interaction with EO data, processing services, and scientific knowledge resources.

\item \textbf{PhiLiveBench, a benchmark for operational EO agents:} multi-step scientific tasks over real EO tools and services, spanning fixed, snapshot-dependent, and live sources, emphasizing cross-tool orchestration, evidence integration, and operational reliability.

\item \textbf{An evidence-grounded evaluation methodology:} deterministic verification of tool use and quantitative outcomes combined with rubric-based assessment of scientific correctness, grounding and completeness, and internal consistency, separating procedural competence from scientific validity.

\end{enumerate}

Data and code are available at \url{https://github.com/Riccardo7-DS/agenticeoecosystem}.

\section{Related Work}
\label{sec:related}

Recent geospatial and EO benchmarks have begun addressing different aspects of evaluating tool-augmented agents. ThinkGeo \cite{shabbir2025thinkgeo} and Earth-Agent \cite{feng2026earthagentunlockinglandscapeearth} evaluate geospatial reasoning, tool use, and task outcomes; UnivEARTH \cite{kao2026towards} assesses executable analyses using Google Earth Engine; and GeoAgentBench \cite{yu2026geoagentbench} and GISAgentBench \cite{pothuri2026gisagentbench} emphasize tool execution and verifiable spatial outputs. TerraBench \cite{nguyen2026terrabench} further incorporates heterogeneous EO data and document-grounded verification. These benchmarks, however, primarily operate within predefined tool ecosystems, curated datasets, or controlled execution environments. PhiLiveBench complements them by targeting cross-source scientific workflows over fixed, snapshot-dependent, and live information sources, in which retrieved literature or knowledge determines subsequent analysis, and by assessing whether conclusions are supported by the evidence gathered during execution.

\section{Methodology}

\subsection{Dataset Construction}

\begin{table*}[t]
\centering
\footnotesize
\setlength{\tabcolsep}{3.5pt}
\caption{Data modalities and sources with their resolution, access type and task counts per category (TG: Tool Grounding, SR: Sequential Reasoning, CS: Cross-agent Synthesis). Tasks requiring several modalities are counted once per modality.}
\label{tab:data_sources}
\begin{tabularx}{\textwidth}{@{}
  >{\raggedright\arraybackslash}p{2.4cm}  
  >{\raggedright\arraybackslash}X         
  >{\raggedright\arraybackslash}p{1.9cm}  
  >{\raggedright\arraybackslash}p{1.6cm}  
  c rrrr @{}}
\toprule
Modality & Sources & Spatial res. & Temporal res. & Access & TG & SR & CS & Total \\
\midrule
\multicolumn{9}{l}{\textit{Observational data}} \\
Reanalysis \& climate & ERA5 single/pressure levels, ERA5-Land, CMIP6 projections & 0.25$^\circ$ / 0.1$^\circ$ / $\sim$100\,km & hourly--monthly & live & 19 & 43 & 24 & 86 \\
Optical imagery & Sentinel-2 MSI L2A, Landsat 8/9 OLI, Sentinel-3 OLCI/SLSTR/SYN, MODIS & 10\,m--1\,km & daily--5\,d & live & 4 & 29 & 29 & 62 \\
Geostationary imagery & MTG-FCI (L1C FDHSI/HRFI, L2 cloud mask, active fire), MSG-SEVIRI & 0.5--3\,km & 5--15\,min & live & 9 & 12 & 7 & 28 \\
SAR imagery & Sentinel-1 GRD (VV/VH) & $\sim$20\,m & 6--12\,d & live & 1 & 0 & 5 & 6 \\
Atmospheric composition & Sentinel-5P TROPOMI L2 (NO$_2$, CH$_4$, CO) & 5.5$\times$3.5\,km & daily & live & 2 & 1 & 3 & 6 \\
Thematic products & MODIS burned area \& land cover, ESA WorldCover, GCOM-C SST & 10\,m--4.6\,km & daily--annual & live & 1 & 0 & 3 & 4 \\
Elevation & Copernicus DEM GLO-30 & 30\,m & single epoch & live & 0 & 2 & 0 & 2 \\
\midrule
\multicolumn{9}{l}{\textit{Knowledge sources}} \\
EO Dashboard narratives & ESA/NASA/JAXA EO Dashboard stories & -- & -- & live & 8 & 7 & 40 & 55 \\
ESA Science Strategy & EO Science Strategy 2040 (GraphRAG) & -- & -- & static & 9 & 9 & 25 & 43 \\
Scientific literature & arXiv & -- & -- & live & 3 & 4 & 14 & 21 \\
EO MOOCs & ESA EO MOOC transcripts & -- & -- & static & 3 & 6 & 11 & 20 \\
\bottomrule
\end{tabularx}
\end{table*}

The benchmark was constructed through a semi-automated, capability-driven process combining LLM-assisted generation and human review. We first inventoried the tools, signatures, and parameters of the integrated MCP servers (Appendix~\ref{par:appendix}), grounding selected MOOC and ESA Earth Observation Science Strategy (EOSS) tasks in their source content. Coverage gaps identified after initial generation guided additional tasks. Each task was paired with reference solutions specifying tool calls, arguments, and dependencies, followed by human validation and refinement for clarity, scientific relevance, and consistency.
Tasks were organised into three categories of increasing workflow complexity: (1) \emph{Tool Grounding}, requiring tool selection and parameterisation for a targeted request, typically involving a single retrieval; (2) \emph{Sequential Reasoning}, requiring dependent operations, typically within one source; and (3) \emph{Cross-agent Synthesis}, requiring coordination across multiple MCP servers and integration of intermediate results.
\subsection{Dataset Statistics}
\begin{figure}[t]
  \centering
  \includegraphics[width=\linewidth]{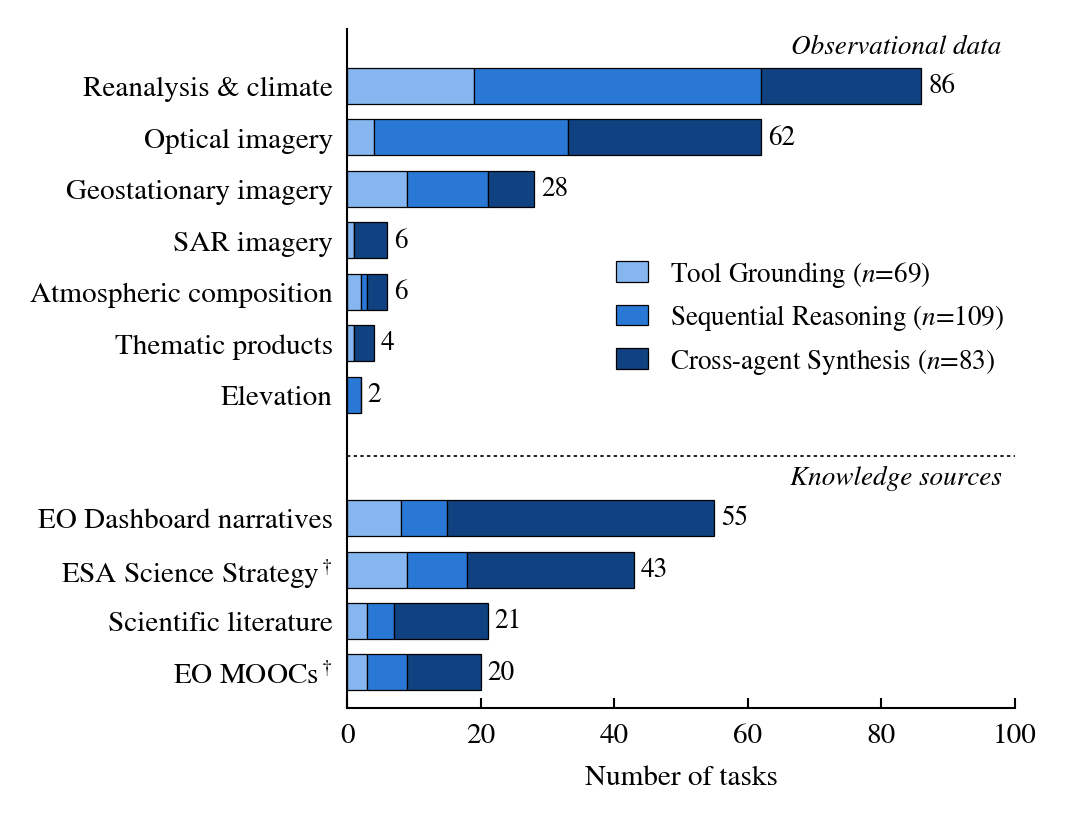}
  \caption{Tasks by data modality and category. Tasks may require multiple modalities. Sources are queried live except static indexes marked $^\dagger$.}
  \label{fig:modalities}
\end{figure}

PhiLiveBench comprises 261 tasks: 69 Tool Grounding, 109 Sequential Reasoning, and 83 Cross-agent Synthesis. Reference solutions contain 1--13 tool calls (median 3) and use 71 distinct tools. Table~\ref{tab:data_sources} summarises the data sources and modalities, while Figure~\ref{fig:modalities} shows their distribution across task categories.
Observational data span reanalysis and climate products (86 tasks, 33\%), optical imagery (62, 24\%), and geostationary imagery (28, 11\%), alongside SAR, atmospheric composition, thematic products, and elevation data. Sources include ERA5, ERA5-Land, CMIP6, Sentinel, Landsat, MODIS, MTG-FCI, and MSG-SEVIRI, covering spatial resolutions from 10\,m to approximately 100\,km and temporal scales from minutes to decades.
Domain knowledge from textual sources is required by 114 tasks (44\%), including EO Dashboard narratives (55), EOSS GraphRAG (43), arXiv (21), and EO MOOC transcripts (20). Source integration increases with task composition: all Tool Grounding tasks use at most one source, compared with 91/109 Sequential Reasoning tasks using exactly one and 70/83 Cross-agent Synthesis tasks combining multiple sources. Of the latter, 58 integrate observational and knowledge sources. Overall, 81 tasks (31\%) require multiple modalities, while 17 (7\%) involve only geospatial operations.
Most tasks depend on evolving information: 223 (85\%) require at least one live source, with another 10 relying exclusively on live geocoding. Only 21 (8\%) use exclusively static sources, while 34 combine live and static sources. Observational archives, EO Dashboard, and arXiv are live, whereas EOSS GraphRAG and MOOCs are fixed local indexes. This distinction matters for evaluation because reference answers may change as external data sources evolve.

\subsection{Evaluation Protocol}
\label{sec:evaluation}

We refer to each evaluated model--configuration pair as a \emph{candidate}. Evaluation considers two complementary levels: \emph{process}, measuring agreement with reference tool workflows, and \emph{outcome}, measuring the correctness, scientific validity, and grounding of results. A total of 261 questions were included in the benchmark. Each question has one answer type (Table~\ref{tab:answer_types}), which determines its assigned outcome evaluations; a question may receive several evaluations.

\begin{table}[t]
\centering
\small
\caption{Answer types and their assigned outcome evaluations. Each question has one answer type but may receive several evaluations, which are averaged into its score $s_q$ (Eq.~\ref{eq:meta}). In total, the 261 questions receive 297 evaluations: 126 AAJ, 108 rubric, 44 numerical and 19 deterministic.}
\label{tab:answer_types}
\begin{tabular}{@{} l r >{\raggedright\arraybackslash}p{3.6cm} @{}}
\toprule
Answer type & $n$ & Assigned evaluations \\
\midrule
Open-ended text   & 88 & Rubric \\
Numerical value   & 39 & Numerical (39), AAJ (17) \\
Artifact          & 37 & AAJ \\
Mixed             & 33 & AAJ (26), Rubric (20), Numerical (5), Det.\ (1) \\
Downloaded files  & 32 & AAJ \\
Set               & 15 & Deterministic \\
Retrieved records & 14 & AAJ \\
Identifier        &  3 & Deterministic \\
\midrule
Total             & 261 & \\
\bottomrule
\end{tabular}
\end{table}

\subsubsection{Process-Level Evaluation}
\label{sec:process_eval}

Execution traces are compared with the ground truth reference workflows using
deterministic trajectory metrics. We measure: \textit{Tools-in-order}, \textit{Tools-Exact-Match}, \textit{Parameter Accuracy}, and \textit{Efficiency}~\cite{feng2026earthagentunlockinglandscapeearth}.
We extend the tool metrics to their agentic versions resulting in \textit{Agent-Exact-Match} and \textit{Agent-In-Order}.
Sequence metrics range from 0 to 1, while the Efficiency metric has no upper
bound. Metrics are averaged over the questions for which a candidate produced
an answer. They describe workflow behavior, not the correctness of the final
answer, and do not enter the meta score.

\subsubsection{Outcome Evaluation}
\label{sec:outcome_eval}
Each question is assigned one or more of four outcome evaluations according to its answer type (Table~\ref{tab:answer_types}): \emph{numerical} checks, \emph{deterministic} checks, \emph{agent-as-a-judge} (AAJ) inspection, and \emph{rubric}-based assessment. All scores are normalised to $[0,2]$, and agreement with a reference workflow is not required for outcome credit.

\paragraph{Numerical}
For deterministic validators, an LLM extracts only values, sets, or identifiers explicitly present in the final answer. For a numerical reference $y$, prediction $\hat y$, and task-specific tolerances, we adopt NumScore, and $\mathrm{Hit@tol}$\cite{nguyen2026terrabench}.
Coordinate errors are additionally reported as WGS84 geodesic distances.

\paragraph{Deterministic}
Sets are normalised using case folding, Unicode normalisation, and declared aliases, then evaluated using precision, recall, $F_1$, and exact match. Time-varying reference inventories are taken from the source responses recorded in the candidate trace. Mappings are assessed against accepted key--label pairs; CRS representations are checked for semantic equivalence, UTM zone and hemisphere jointly, and API identifiers by exact match. Applicable deterministic metrics $m_d\in[0,1]$ are combined as
\begin{equation}
S_{\mathrm{det}}=\frac{2}{|D|}\sum_{d\in D}m_d,
\end{equation}
where $D$ contains the assigned deterministic metrics for that evaluation.

\paragraph{Agent-as-a-Judge (AAJ)}
AAJ evaluates artifacts, retrievals, downloads, and other assigned checks from recorded tool responses and outputs, optionally consulting a read-only GIS specialist tool for raster/NetCDF properties, coordinate systems, extents, and distances. Retrievals are verified against responses recorded during execution, distinguishing valid empty results from service errors. The AAJ verdict is $S_{\mathrm{AAJ}}\in\{0,1,2\}$ where 0 stands for wrong, 1 partially correct and 2 fully correct answer.

\paragraph{Rubric}
For open-ended answers, LLM judges score scientific correctness, grounding and completeness, and internal consistency using the final response, execution trace, and verification evidence. With criterion scores $r_c\in\{0,1,2\}$ and weights $w_c$ summing to one,
\begin{equation}
S_{\mathrm{rubric}}=\sum_{c\in C}w_c r_c.
\end{equation}
An assigned evaluation that cannot be validated receives zero credit under the conservative scoring policy.

\subsubsection{Meta Score and Reporting}
\label{sec:meta_score}
For each question $q$, let $E_q$ be its set of assigned, implemented outcome evaluations. An assigned check lacking an implementation for \emph{every} candidate is excluded from $E_q$; otherwise missing, errored, unvalidated, or unverifiable evaluations, as well as missing answers, contribute zero. Each available evaluation is scaled to $[0,2]$: AAJ and rubric scores are already on this scale, while numerical and deterministic scores on $[0,1]$ are multiplied by two. Where a check is judged by multiple models, its judge scores are averaged before combining checks. The question and overall meta scores are
\begin{equation}
 s_q=\frac{1}{|E_q|}\sum_{e\in E_q}S_{q,e},\qquad
 M=\frac{1}{261}\sum_{q\in Q}s_q,
 \label{eq:meta}
\end{equation}

With $\quad |Q|=261$. Thus, each question contributes equally regardless of its category or number of assigned checks. For transparency, treating unavailable or unverifiable assigned checks as zero yields a conservative estimate of verified benchmark performance.

\begin{table*}[h!]
\centering
\small
\setlength{\tabcolsep}{5pt}
\caption{Overall meta scores and performance across outcome
evaluation methods, averaged over three judge runs.
All scores are reported on a 0--2 scale.
Params: total parameters (total/active for mixture-of-experts models).
Best results per column are highlighted in bold.}
\label{tab:meta_evaluation}
\begin{tabular}{@{}lrrrrrr@{}}
\toprule
\textbf{Candidate} &
\textbf{Params} &
\textbf{Meta Score} &
\textbf{AAJ} &
\textbf{Rubric} &
\textbf{Numerical} &
\textbf{Deterministic} \\
\midrule
DeepSeek-V4-Flash-Vision-Exp-multi & 284B / 13B
    & \textbf{0.856} & \textbf{1.196}
    & 0.740 & \textbf{0.424} & 0.404 \\
Qwen3.6-27B & 27B
    & 0.790 & 1.021
    & \textbf{0.823} & 0.138 & 0.386 \\
Mistral-Small-4 & 119B / 6.5B
    & 0.717 & 1.056
    & 0.581 & 0.235 & 0.281 \\
MiMo-V2.6-Flash-multi & 309B / 15B
    & 0.699 & 1.042
    & 0.536 & 0.212 & \textbf{0.456} \\
Mistral-Large & 675B / 41B
    & 0.650 & 0.963
    & 0.540 & 0.091 & 0.263 \\
GLM-5.3-Flash-OR & 320B / 18B
    & 0.618 & 1.119
    & 0.283 & 0.183 & 0.316 \\
EVE-Instruct-multi & 24B
    & 0.545 & 0.762
    & 0.499 & 0.069 & 0.333 \\
Mistral-Small-3.2-single & 24B
    & 0.464 & 0.619
    & 0.419 & 0.295 & 0.193 \\
EVE-Instruct-single & 24B
    & 0.361 & 0.672
    & 0.075 & 0.273 & 0.105 \\
Qwen3-8B & 8B
    & 0.342 & 0.540
    & 0.259 & 0.091 & 0.175 \\
Mistral-Small-3.2-multi & 24B
    & 0.290 & 0.394
    & 0.275 & 0.036 & 0.105 \\
OpenEarthAgent & 4B
    & 0.187 & 0.405
    & 0.006 & 0.000 & 0.105 \\
\bottomrule
\end{tabular}
\end{table*}

\subsection{Domain-specialized models}


EVE-Instruct \cite{atrio-etal-2026-eve} is the domain-specialized LLM of the Earth Virtual Expert (EVE) framework, trained on 5.3 billion tokens of Earth Science text from 22 institutions. Its training combines synthetic instruction fine-tuning (10.7 billion tokens), general-domain replay to preserve general capabilities, and Direct Preference Optimization (DPO) for alignment. OpenEarthAgent \cite{shabbir2026openearthagent} is fine-tuned through supervised learning on validated agentic reasoning traces, targeting improved tool-use validity, spatial consistency, and multi-step geospatial reasoning.

\subsection{Architecture}

The system adopts a hierarchical supervisor--sub-agent architecture
implemented using the Google Agent Development Kit (ADK).
Each specialised sub-agent $A_i$ combines a language model with
a domain-specific toolkit $T_i$, exposed through a dedicated
Model Context Protocol (MCP) server:
\begin{equation}
A_i = f_{\mathrm{LLM}_i}(\cdot; T_i, p_i),
\qquad i = 1,\ldots,n,
\end{equation}
where $p_i$ denotes the sub-agent's system instructions.
All text-based sub-agents share the supervisor's underlying LLM,
differing only in their instructions and available tools, while
the vision sub-agent employs a separate vision--language model.

The supervisor $S$ receives a user query $x$, decomposes it
into sub-tasks, and coordinates their execution by delegating
to the appropriate sub-agents, potentially across multiple
sequential steps. The resulting response is expressed as
\begin{equation}
y = S\bigl(x,\{A_i\}_{i=1}^{n}\bigr).
\end{equation}

For multi-turn interactions, the supervisor additionally
conditions on the session history $H_{t-1}$:
\begin{equation}
y_t = S\bigl(x_t,H_{t-1},\{A_i\}_{i=1}^{n}\bigr),
\end{equation}
where
\begin{equation}
H_{t-1} = \{(x_k,\tau_k,y_k)\}_{k=1}^{t-1},
\end{equation}
and $\tau_k$ denotes the execution trajectory, including
tool interactions, at turn $k$. Benchmark tasks are executed
in isolated sessions with $H_0=\emptyset$. Long-term context
management and history compression are beyond the scope
of this work.

The current implementation comprises a supervisor and ten
specialised sub-agents, summarised in Table~\ref{tab:subagents} (Appendix~\ref{par:appendix}).

\section{Results}
We evaluated outcomes on 261 questions using the evaluation methods described in Section~\ref{sec:evaluation}. All scores are reported on a 0--2 scale and averaged over three judge runs, as shown in Table~\ref{tab:meta_evaluation}. DeepSeek-V4-Flash-Vision-Exp achieved the highest overall meta score (0.856), followed by Qwen3.6-27B (0.790), Mistral-Small-4 (0.717), MiMo-V2.6-Flash (0.699), and Mistral-Large (0.650). DeepSeek also led agent-as-a-judge (AAJ) evaluation (1.196) and numerical evaluation (0.424), whereas Qwen3.6-27B achieved the highest rubric score (0.823) and MiMo-V2.6-Flash led deterministic validation (0.456). OpenEarthAgent scored lowest overall (0.187). The effect of hierarchical delegation varied across models. EVE-Instruct improved substantially in the multi-agent configuration (0.545 versus 0.361), whereas Mistral-Small-3.2 performed worse with hierarchical delegation (0.290 versus 0.464). These contrasting results suggest that multi-agent orchestration does not consistently improve outcomes and that its effectiveness depends on the underlying model and its ability to coordinate sub-tasks.

\begin{table*}[h!]
\centering
\caption{Average model performance by MCP server,
averaged over three judges (maximum score: 2).
Questions involving multiple servers contribute to
each relevant column; server categories are therefore
not mutually exclusive. Best scores are in bold.}
\label{tab:mcp_performance}
\scriptsize
\setlength{\tabcolsep}{3.5pt}
\resizebox{\textwidth}{!}{%
\begin{tabular}{@{}lrrrrrrrrrr@{}}
\toprule
\textbf{Candidate} &
\textbf{EO Dash.} &
\textbf{GraphRAG} &
\textbf{MOOCs} &
\textbf{arXiv} &
\textbf{CDSE} &
\textbf{GEE} &
\textbf{EUMETSAT} &
\textbf{Climate} &
\textbf{GIS} &
\textbf{VLM} \\
& (55) & (43) & (20) & (21) & (171)
& (8) & (28) & (93) & (40) & (49) \\
\midrule
DeepSeek-V4-Flash-Vision-Exp-multi
& 0.924 & \textbf{0.825} & 0.923
& 0.902 & \textbf{0.863}
& \textbf{1.042} & \textbf{0.732}
& 0.844 & \textbf{0.913} & 0.670 \\
Qwen3.6-27B
& \textbf{0.958} & 0.706 & \textbf{1.105}
& 0.670 & 0.802 & 0.317 & 0.526
& 0.823 & 0.575 & \textbf{0.891} \\
Mistral-Small-4
& 0.797 & 0.624 & 0.911
& 0.687 & 0.732 & 0.450 & 0.602
& \textbf{0.863} & 0.526 & 0.480 \\
MiMo-V2.6-Flash-multi
& 0.769 & 0.684 & 0.765
& \textbf{0.932} & 0.685 & 0.221 & 0.365
& 0.717 & 0.702 & 0.428 \\
Mistral-Large-3
& 0.764 & 0.629 & 0.780
& 0.848 & 0.637 & 0.658 & 0.624
& 0.620 & 0.662 & 0.451 \\
GLM-5.3-Flash-OR
& 0.472 & 0.464 & 0.860
& 0.776 & 0.631 & 0.083 & 0.552
& 0.774 & 0.655 & 0.299 \\
EVE-Instruct-multi
& 0.541 & 0.500 & 0.731
& 0.489 & 0.523 & 0.471 & 0.421
& 0.525 & 0.458 & 0.491 \\
Mistral-Small-3.2-single
& 0.389 & 0.262 & 0.729
& 0.340 & 0.450 & 0.179 & 0.264
& 0.549 & 0.306 & 0.421 \\
EVE-Instruct-single
& 0.171 & 0.163 & 0.392
& 0.349 & 0.349 & 0.083 & 0.338
& 0.601 & 0.160 & 0.061 \\
Qwen3-8B
& 0.391 & 0.260 & 0.559
& 0.417 & 0.275 & 0.025 & 0.473
& 0.234 & 0.224 & 0.302 \\
Mistral-Small-3.2-multi
& 0.243 & 0.407 & 0.507
& 0.537 & 0.206 & 0.046 & 0.255
& 0.155 & 0.227 & 0.269 \\
OpenEarthAgent
& 0.130 & 0.143 & 0.225
& 0.222 & 0.158 & 0.000 & 0.250
& 0.251 & 0.087 & 0.027 \\
\bottomrule
\end{tabular}%
}
\end{table*}

\paragraph{Effect of task composition.}
Performance did not decline monotonically with task complexity (Table~\ref{tab:difficulty_performance}), as Sequential Reasoning often outperformed Tool Grounding. DeepSeek led all three categories (0.818, 0.935, and 0.784), followed by Qwen3.6-27B (0.700, 0.861, and 0.773). Cross-agent Synthesis remained the main challenge, with ten of twelve models scoring below 0.65, highlighting persistent difficulties in integrating information across agents.

\paragraph{Scientific quality of answers.}
The evaluation methods revealed substantial differences between the quality of open-ended responses and the correctness of verifiable outputs. Qwen3.6-27B achieved the highest rubric-based score (0.823), followed by DeepSeek (0.740), while GLM-5.3-Flash scored 0.283 despite achieving a relatively high AAJ score (1.119). This discrepancy illustrates that satisfactory performance under one evaluation method does not necessarily translate into scientifically adequate answers under another. Numerical and deterministic performance remained comparatively low across all candidates. Even the strongest models achieved only 0.424 on numerical evaluation and 0.456 on deterministic validation. These results highlight the difficulty of producing precise, verifiable outputs in multi-step EO workflows, beyond generating plausible textual responses.

\paragraph{Performance by service.}
As shown in Table~\ref{tab:mcp_performance}, performance varied substantially across MCP servers. DeepSeek achieved the highest scores on five of the ten service categories, including EOSS GraphRAG (0.825), CDSE (0.863), GEE (1.042), EUMETSAT (0.732), and GIS tools (0.913). Qwen3.6-27B led EO Dashboard (0.958), MOOCs (1.105), and VLM tools (0.891), while Mistral-Small-4 performed best on Climate tasks (0.863) and MiMo-V2.6-Flash-multi on Arxiv (0.932). Performance was generally stronger on several retrieval-oriented services than on tasks involving more complex geospatial operations, although this pattern was not uniform across models. In particular, GEE performance varied considerably, ranging from 0.000 for OpenEarthAgent to 1.042 for DeepSeek. However, GEE contained only eight questions, making these comparisons sensitive to individual tasks. More broadly, service categories overlap because a question may involve multiple MCP servers; their scores therefore describe performance on different, non-exclusive subsets of tasks.

\begin{table*}[t]
  \centering
  \small
  \caption{Deterministic trajectory metrics for the evaluated candidates.
  Alignment metrics are higher-is-better. Efficiency is the ratio of
  candidate to reference tool calls and is interpreted alongside task
  success.}
  \label{tab:workflow}
  \begin{tabular}{@{} l ccc cc c @{}}
  \toprule
   & \multicolumn{3}{c}{Tool level}
   & \multicolumn{2}{c}{Agent level} & \\
  \cmidrule(lr){2-4}
  \cmidrule(lr){5-6}
  Candidate
  & In order
  & Exact match
  & Param.\ acc.
  & In order
  & Exact match
  & Efficiency \\
  \midrule
  DeepSeek-V4-Flash-Vision-Exp-multi
    & \textbf{0.652} & 0.363 & 0.158
    & \textbf{0.739} & \textbf{0.656} & 4.58 \\

  Qwen3.6-27B
    & 0.612 & \textbf{0.416} & 0.165
    & 0.713 & 0.648 & 2.56 \\

  Mistral-Small-4
    & 0.548 & 0.374 & 0.117
    & 0.668 & 0.595 & 2.57 \\

  MiMo-V2.6-Flash-multi
    & 0.627 & 0.365 & 0.172
    & 0.736 & 0.635 & 9.83 \\

  Mistral-Large-3
    & 0.572 & 0.346 & 0.127
    & 0.671 & 0.612 & 2.75 \\

  GLM-5.3-Flash-OR
    & 0.619 & 0.374 & \textbf{0.173}
    & 0.734 & 0.641 & 3.71 \\

  EVE-Instruct-multi
    & 0.507 & 0.364 & 0.119
    & 0.649 & 0.583 & 1.38 \\

  Mistral-Small-3.2-single
    & 0.408 & 0.302 & 0.112
    & 0.607 & 0.580 & 0.90 \\

  EVE-Instruct-single
    & 0.523 & 0.404 & 0.123
    & 0.667 & 0.625 & 1.24 \\

  Qwen3-8B
    & 0.510 & 0.393 & 0.147
    & 0.604 & 0.544 & 1.52 \\

  Mistral-Small-3.2-multi
    & 0.328 & 0.266 & 0.069
    & 0.408 & 0.389 & 0.59 \\

  OpenEarthAgent
    & 0.408 & 0.297 & 0.101
    & 0.548 & 0.522 & 1.54 \\
  \bottomrule
  \end{tabular}
\end{table*}

\begin{table*}[t]
\centering
\small
\setlength{\tabcolsep}{8pt}
\caption{Average model performance by task complexity level,
averaged over three judges (maximum score: 2).
Best scores per category are highlighted in bold.}
\label{tab:difficulty_performance}
\begin{tabular}{@{}lrrr@{}}
\toprule
\textbf{Candidate} &
\textbf{Tool Grounding (69)} &
\textbf{Sequential Reasoning (109)} &
\textbf{Cross-agent Synthesis (83)} \\
\midrule
DeepSeek-V4-Flash-Vision-Exp-multi
    & \textbf{0.818} & \textbf{0.935} & \textbf{0.784} \\
Qwen3.6-27B
    & 0.700 & 0.861 & 0.773 \\
Mistral-Small-4
    & 0.656 & 0.829 & 0.620 \\
MiMo-V2.6-Flash-multi
    & 0.681 & 0.808 & 0.572 \\
Mistral-Large
    & 0.583 & 0.709 & 0.627 \\
GLM-5.3-Flash-OR
    & 0.499 & 0.771 & 0.516 \\
EVE-Instruct-multi
    & 0.483 & 0.694 & 0.401 \\
Mistral-Small-3.2-single
    & 0.598 & 0.579 & 0.203 \\
EVE-Instruct-single
    & 0.490 & 0.443 & 0.146 \\
Qwen3-8B
    & 0.406 & 0.395 & 0.217 \\
Mistral-Small-3.2-multi
    & 0.320 & 0.340 & 0.200 \\
OpenEarthAgent
    & 0.167 & 0.280 & 0.082 \\
\bottomrule
\end{tabular}
\end{table*}

\paragraph{Tool and agent workflow metrics}
All models showed higher agent-level (0.41--0.74) than tool-level (0.33--0.65) in-order agreement, indicating that reproducing the expected service sequence was easier than matching individual tool calls. Parameter accuracy remained low (0.07--0.17), highlighting difficulties in specifying correct arguments, such as dates, bounding boxes, and collection identifiers.
DeepSeek-V4-Flash-Vision-Exp achieved the highest tool- and agent-level in-order agreement (0.65 and 0.74), followed closely by MiMo-V2.6-Flash (0.63 and 0.74) and GLM-5.3-Flash (0.62 and 0.73). Qwen3.6-27B led tool exact-prefix agreement (0.42), while GLM-5.3-Flash achieved the highest parameter accuracy (0.17). Mistral-Small-3.2 (multi) showed the lowest tool-sequence agreement (0.33).
Call-count ratios varied substantially. Mistral-Small-3.2 (multi) made fewer calls than the reference (0.59), potentially indicating early termination, whereas MiMo-V2.6-Flash (9.83), DeepSeek (4.58), and GLM-5.3-Flash (3.71) followed considerably longer trajectories. However, additional calls may reflect exploration, verification, or recovery rather than inefficiency.
Workflow agreement did not necessarily predict outcome quality. EVE-Instruct achieved higher tool exact-prefix agreement in its single-agent configuration (0.40 vs.\ 0.36), despite a lower outcome score (0.36 vs.\ 0.55). This reinforces the need to evaluate procedural correctness and scientific validity independently.

\paragraph{Performance by model size}

We examine the relationship between model size and benchmark performance across the 12 configurations (see Appendix \ref{fig:correlation}). Total parameter count is positively correlated with the overall meta score (Spearman's $\rho = 0.74$, $p = 0.006$), with similar associations for AAJ, rubric-based evaluation, and deterministic checks. In contrast, active parameter count shows no significant association with overall performance ($\rho = 0.14$, $p = 0.67$).

\section{Conclusion}

We introduced PhiLiveBench, a benchmark of 261 human-validated, multi-step Earth Observation (EO) tasks, supported by an MCP-based ecosystem for single- and multi-agent execution across live, snapshot-dependent, and fixed information sources. By evaluating workflow agreement separately from outcome quality, PhiLiveBench assesses both procedural competence and scientific validity.
Our results reveal persistent limitations in compositional EO reasoning. Even the best-performing model, DeepSeek-V4-Flash-Vision-Exp, achieved only 0.856 on a 0--2 scale. While sequential reasoning often outperformed tool grounding, cross-agent synthesis remained challenging, and numerical and deterministic accuracy was consistently low.
Domain specialisation alone did not guarantee better performance: EVE-Instruct trailed several general-purpose models, while OpenEarthAgent ranked last. However, it is important to say that inferences from the latter were performed in zero-shot settings. Architectural effects were model-dependent, with hierarchical delegation improving EVE-Instruct (0.361 to 0.545) but reducing Mistral-Small-3.2 performance (0.464 to 0.290). Finally, workflow agreement did not necessarily predict outcome quality, highlighting the importance of evaluating execution processes and scientifically grounded results independently.

\newpage





\section*{Limitations}

Several limitations arise from the benchmark's live execution setting. As external services and data archives evolve, task outcomes depend on the state of the underlying sources at evaluation time. Preserved execution trajectories and artifacts support auditability but do not guarantee exact reproducibility, making PhiLiveBench primarily a measure of operational reliability rather than a static leaderboard. Furthermore, assigning zero scores to unverifiable rubric criteria conflates insufficient evidence with incorrect or unsupported claims; consequently, the observed grounding gap should not be interpreted as a direct measure of fabrication. Per-service scores for Google Earth Engine rest on only eight questions, so a single question can substantially change a model's score. Hence, these results should be read as indicative only.

Overall, the findings expose a critical limitation of current agentic EO systems: selecting appropriate tools and executing plausible workflows does not ensure scientifically valid, evidence-grounded conclusions. Addressing this gap will require training and evaluation approaches that explicitly reward consistency between intermediate tool outputs, scientific reasoning, and final answers, rather than improvements in tool selection alone.

\bibliography{custom}

\appendix
\section{Custom MCP Servers and Sub-agents}
\label{par:appendix}

While most servers in the ecosystem wrap established libraries or public APIs (GEE, Arxiv, GIS operations), three were developed specifically for this work.

\paragraph{EO Dashboard.} The Earth Observing Dashboard 
is a joint ESA--NASA--JAXA platform that shares scientifically grounded insights on global environmental change with the public through curated narratives. These are data-driven stories to which storytellers, educators, and researchers from the wider community can also contribute. Each narrative is grounded in one or more EO indicator datasets published in a shared STAC catalogue. The custom build EO Dashboard MCP server queries the public narrative index and the trilateral STAC catalogue directly, exposing tools to list and search narratives by keyword or theme, retrieve their full content, resolve the STAC collections a narrative references, and retrieve sample items from a collection. Unlike the other two retrieval servers mentioned below, the EO Dashboard MCP server operates on live data rather than a pre-built index.


\paragraph{ESA Science Strategy GraphRAG} The ESA EO Science Strategy 2040 is served through a GraphRAG server on Memgraph, which stores both document chunks and a knowledge-graph ontology. Three source documents (the Science Strategy 2040, its Guiding Questions, and the D5 Geophysical Observables deliverable) were split into 129 chunks and embedded with \texttt{nasa-smd-ibm-st-v2} (768 dimensions). The ontology has 398 nodes of ten types, including areas of action, science questions, objectives and acronyms, linked by 398 typed relationships (e.g.\ \textsc{addresses}, \textsc{informs}). Chunks are attached to nodes via \textsc{discusses} edges. The server exposes three tools: vector retrieval of the top-$k$ chunks expanded with their linked nodes and neighbours, read-only Cypher queries, and enumeration of nodes by type.

\paragraph{EO MOOCs.} Transcripts of 343 ESA Earth Observation MOOC videos (73\% English; the rest in nine other languages) are stored as one record per video in a local Qdrant collection and embedded with the same \texttt{nasa-smd-ibm-st-v2} encoder (cosine similarity). A tool retrieves the 20 nearest transcripts and reranks them with a cross-encoder 
(\texttt{ms-marco-MiniLM-L-6-v2}), returning the top five.

\begin{table}[t]
\centering
\small
\caption{Specialised sub-agents and their capabilities.}
\label{tab:subagents}
\begin{tabular}{@{}lp{0.55\columnwidth}@{}}
\toprule
\textbf{Sub-agent} & \textbf{Capability} \\
\midrule
\texttt{eo\_stac\_agent}
& EO Dashboard narratives and STAC catalogue retrieval \\

\texttt{cdse\_agent}
& Copernicus Data Space imagery and geocoding \\

\texttt{eumetsat\_agent}
& EUMETSAT satellite products (MTG, MSG) \\

\texttt{climate\_agent}
& ERA5 reanalysis and CMIP6 retrieval and NetCDF inspection \\

\texttt{gee\_agent}
& Google Earth Engine datasets (MODIS, VIIRS, GPM) \\

\texttt{gis\_agent}
& Raster/vector processing and spatial analysis \\

\texttt{vlm\_agent}
& EO image interpretation using a vision--language model \\

\texttt{arxiv\_rag\_agent}
& Scientific literature retrieval (arXiv) \\

\texttt{mooc\_rag\_agent}
& ESA EO MOOC transcript retrieval \\

\texttt{graph\_rag\_agent}
& ESA EO Science Strategy knowledge-graph retrieval \\
\bottomrule
\end{tabular}
\end{table}

\clearpage
\section{Supplementary figures}
\begin{figure}[h!]
    \centering
    \includegraphics[
        width=\textwidth,
        keepaspectratio
    ]{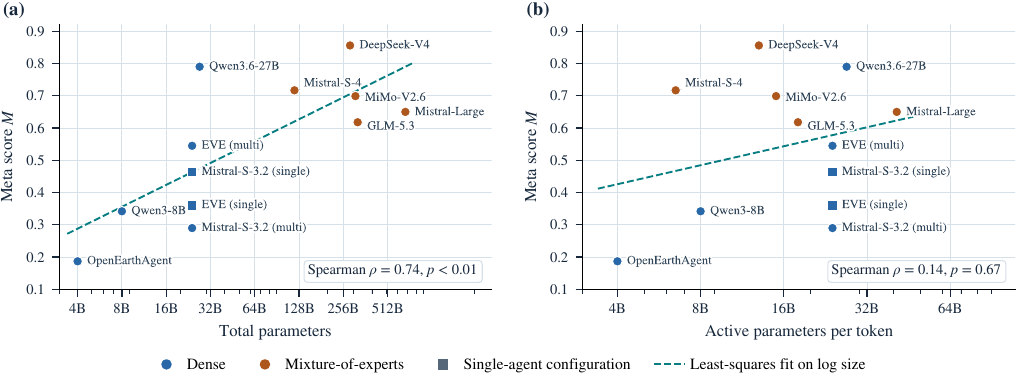}
    \caption{Relationship between model size and benchmark performance
    across the evaluated configurations.}
    \label{fig:correlation}
\end{figure}

\end{document}